\documentclass[11pt]{article}
\usepackage{acl}
\usepackage{times}
\usepackage{latexsym}
\usepackage{graphicx}
\usepackage{booktabs}
\usepackage{amsmath,amssymb}
\usepackage{microtype}

\newcommand{\Nanchors}{192}
\newcommand{\PfuncCore}{0.999}
\newcommand{\PfuncCoreLo}{0.998}
\newcommand{\PfuncCoreHi}{1.000}
\newcommand{\PfuncDtwoL}{1.000}
\newcommand{\PfuncDiff}{-0.001}
\newcommand{\PfuncDiffLo}{-0.002}
\newcommand{\PfuncDiffHi}{0.000}
\newcommand{\PparamCore}{0.000}
\newcommand{\PparamDtwoL}{0.000}
\newcommand{\PparamSent}{0.133}
\newcommand{\WinParamCore}{0.107}
\newcommand{\WinParamDtwoL}{0.068}
\newcommand{\WinParamSent}{0.925}
\newcommand{\JSparaCore}{0.002}
\newcommand{\JSparaDtwoL}{0.002}
\newcommand{\JSeOneCore}{0.168}
\newcommand{\JSeOneDtwoL}{0.158}
\newcommand{\JSeTwoCore}{0.337}
\newcommand{\JSeTwoDtwoL}{0.317}
\newcommand{\JSeFourCore}{0.673}
\newcommand{\JSeFourDtwoL}{0.630}
\newcommand{\JSchCore}{0.671}
\newcommand{\JSchDtwoL}{0.629}
\newcommand{\JSkCore}{0.0008}
\newcommand{\JSkDtwoL}{0.0002}
\newcommand{\JSnCore}{0.0007}
\newcommand{\JSnDtwoL}{0.0008}
\newcommand{\AccChCore}{1.000}
\newcommand{\AccChDtwoL}{0.999}
\newcommand{\AccKpCore}{0.998}
\newcommand{\AccKpDtwoL}{1.000}
\newcommand{\ArgECore}{0.251}
\newcommand{\ArgEDtwoL}{0.250}
\newcommand{\RhoCore}{0.844}
\newcommand{\RhoDtwoL}{0.845}
\newcommand{\PnameCore}{0.153}
\newcommand{\PnameCoreLo}{0.121}
\newcommand{\PnameCoreHi}{0.187}
\newcommand{\PnameDtwoL}{0.211}
\newcommand{\PnameDtwoLLo}{0.175}
\newcommand{\PnameDtwoLHi}{0.250}
\newcommand{\InstCore}{0.999}
\newcommand{\InstDtwoL}{1.000}
\newcommand{\InstNone}{0.089}
\newcommand{\IdIclS}{0.869}
\newcommand{\IdIclD}{0.459}
\newcommand{\IdIclR}{0.728}
\newcommand{\IdDtwoLS}{0.731}
\newcommand{\IdDtwoLD}{0.259}
\newcommand{\IdDtwoLR}{0.681}
\newcommand{\IdCoreS}{0.640}
\newcommand{\IdCoreD}{0.272}
\newcommand{\IdCoreR}{0.569}
\newcommand{\IdNoneS}{0.186}
\newcommand{\IdNoneD}{0.143}
\newcommand{\IdNoneR}{0.482}
\newcommand{\RatioS}{0.88}
\newcommand{\RatioD}{1.05}
\newcommand{\RatioR}{0.83}
\newcommand{\ExtRatio}{0.863}
\newcommand{\ExtRatioLo}{0.840}
\newcommand{\ExtRatioHi}{0.886}
\newcommand{\ExtDiff}{-0.047}
\newcommand{\ExtDiffLo}{-0.056}
\newcommand{\ExtDiffHi}{-0.039}
\newcommand{\ExtGapCore}{0.472}
\newcommand{\ExtGapDtwoL}{0.561}
\newcommand{\CftCore}{-0.018}
\newcommand{\CftDtwoL}{-0.019}
\newcommand{\OodCore}{0.502}
\newcommand{\OodDtwoL}{0.537}

\newcommand{\OodRatio}{0.935}

\newcommand{\CompKEightCore}{0.306}
\newcommand{\CompKEightDtwoL}{0.402}
\newcommand{\CompKEightIcl}{0.880}
\newcommand{\CompKEightNone}{0.183}
\newcommand{\CompRetCore}{0.510}
\newcommand{\CompRetDtwoL}{0.594}
\newcommand{\FtCoreS}{0.590}
\newcommand{\FtDtwoLS}{0.665}
\newcommand{\NparamsCore}{26,624}
\newcommand{\NparamsDtwoL}{4,792,320}
\newcommand{\StorageRatio}{180}
\newcommand{\InterpZero}{0.99}
\newcommand{\InterpMid}{0.78}
\newcommand{\InterpOne}{0.13}
\newcommand{\MidP}{0.045}
\newcommand{\TttCoreGain}{0.039}
\newcommand{\TttCoreGainLo}{0.006}
\newcommand{\TttCoreGainHi}{0.071}
\newcommand{\TttCoreBelow}{-0.058}
\newcommand{\TttDtwoLGain}{0.044}
\newcommand{\TttDtwoLGap}{-0.199}

\title{What the Weights Say and What the Model Knows}

\author{
  Roy Abel \\
  Weizmann Institute of Science \\
  \And
  Shimon Ullman \\
  Weizmann Institute of Science \\
}

\begin{document}
\maketitle

\begin{abstract}
A hypernetwork can compile a document into a low-rank adapter on a frozen language model.
We measure what that adapter stores, in the weights and in the answers, on the same controlled documents.
Cosine similarity in the adapter ranks a one-fact edit as closer to the original than a paraphrase of the same facts.
The probability that the paraphrase is closer is \PparamCore{} for a shared-basis core and for the official Doc-to-LoRA checkpoint, against \PparamSent{} for a sentence embedding.
The same comparison on answer distributions reverses.
A paraphrase is closer than a one-fact edit with probability \PfuncCore{} for the core and \PfuncDtwoL{} for Doc-to-LoRA.
Changing one attribute switches that answer and leaves the other answers in place.
Changing the template, or the entity's name, does not.
The installed function supports question answering and captures about half the gain of placing the document in the prompt.
The core, which stores \StorageRatio{} times fewer numbers per document, does not improve on Doc-to-LoRA outside the training distribution, and summing adapters remains far below in-context reading.
Amortized document adapters are a wording space that implements an attribute-value memory.
\end{abstract}

\section{Introduction}

Putting a document in a language model's prompt is a reliable way to make the model answer from that document, and it spends context on every question.
Doc-to-LoRA replaces the prompt with a hypernetwork: one forward pass reads the document and emits a LoRA, and the frozen model then answers with that adapter installed \citep{charakorn2026doctolora,hu2022lora}.
A shared-basis variant emits only a small core matrix per layer.
Both are concrete proposals for a parametric document memory.
Whether they are one depends on what the adapter contains.

An adapter can be inspected in two places.
The parameters are a vector, and cosine similarity says which documents land near each other.
The function is the distribution over answers once the adapter is installed.
These two descriptions can disagree.
A space can be dominated by the template a fact was written in, while the answers still track the fact.

We measure both descriptions on one set of fictional biographies and company sketches.
Each entity is rendered in several templates, and edited by changing one or more attributes or by replacing the name.
The parameter comparison and the answer comparison use the same anchors.
We run the comparison for the official Doc-to-LoRA checkpoint and for a core hypernetwork trained from scratch in the same recipe, on Gemma-2-2B-IT \citep{gemmateam2024gemma2}.

The two spaces order the documents differently.
In the weights, a paraphrase is never closer than a one-attribute edit.
In the answers, it almost always is.
The edited attribute moves, the attributes that were kept do not, and the entity name is not part of the installed function.
The same split holds for both hypernetworks.
Question-answering evaluations then bound what that function is worth: it recovers a large share of in-context reading on documents like those used in training, about half of that gain on distant documents, and it does not become in-context reading when several adapters are added together.

\section{Two document adapters}
\label{sec:adapters}

Both systems freeze Gemma-2-2B-IT and adapt only the \texttt{down\_proj} matrices.
Doc-to-LoRA (D2L) maps a document to a rank-$r$ update $\Delta W = B^{\top} A$ at each adapted layer.
We use the released checkpoint at step 80{,}000.
Across 26 layers the generated factors contain \NparamsDtwoL{} numbers per document.

The core hypernetwork uses the same body and the same training mixture, and a smaller head.
Two matrices $A^{\star}$ and $B^{\star}$ are shared by every document.
The hypernetwork emits a core $C \in \mathbb{R}^{r \times r}$ per layer, with $r = 32$, and the update is
\begin{equation}
\Delta W = {B^{\star}}^{\top} C A^{\star}.
\end{equation}
A document is then \NparamsCore{} numbers, \StorageRatio{} times fewer than D2L.
The core run is trained from scratch for 80{,}000 steps.
We call this checkpoint Core.
It is a storage experiment, not a claim that the smaller code is a better memory.
Section~\ref{sec:qa} measures that comparison directly.

D2L's factors have a gauge freedom: $(A, B)$ and $(Q^{-1} A, Q^{\top} B)$ implement the same $\Delta W$.
Parameter comparisons use the gauge-invariant update $\Delta W$, with similarity the sum over layers of the Frobenius inner product, then cosine.
Core's $C$ is compared in the same $\Delta W$ geometry, so the two checkpoints are not scored in unrelated coordinates.

\section{A controlled facts probe}
\label{sec:probe}

The probe is a set of fictional people and companies, each with four attributes drawn from pools of twelve values: city, profession, birth year, and instrument, or city, product, founding year, and chief executive.
There are 96 entities.
Each entity is written in eight surface templates.
Edits are applied in two of those templates, and each of those documents is an anchor, giving \Nanchors{} anchors.
An edit changes one, two, or all four attributes to a different value from the same pool, or replaces the entity name and keeps every attribute.

The behavior of an anchor is the model's distribution over the twelve candidates for each attribute.
The four questions are the questions written for the original entity, and they are held fixed for the paraphrase and for every edit.
A template change and a same-wording edit are therefore scored on identical prompts.
The distance between two documents is the mean Jensen--Shannon divergence of those four distributions, in nats.
Two different one-hot distributions have divergence $\ln 2 \approx 0.693$.
We also record the argmax answer and whether it equals the attribute value written in the document being scored.

The parameter comparison asks the same question with cosine similarity in place of divergence.
Closer means smaller divergence for answers, and larger cosine for weights.
The headline statistic is the fraction of anchors for which the paraphrase is closer than the one-attribute edit.
Answer-side intervals are a 95\% bootstrap over the \Nanchors{} anchors.
The parameter-side statistic is computed on the saved geometry for the same anchors.

A content-addressed function puts the paraphrase closer than the one-attribute edit.
A wording space does the reverse, because a paraphrase changes most of the tokens and a one-attribute edit changes few of them.
A sentence embedding of the same texts (\texttt{all-mpnet-base-v2}; \citealp{reimers2019sentencebert}) is the surface-form control.

\section{Parameters and answers disagree}
\label{sec:split}

\begin{figure*}[t]
\centering
\includegraphics[width=\textwidth]{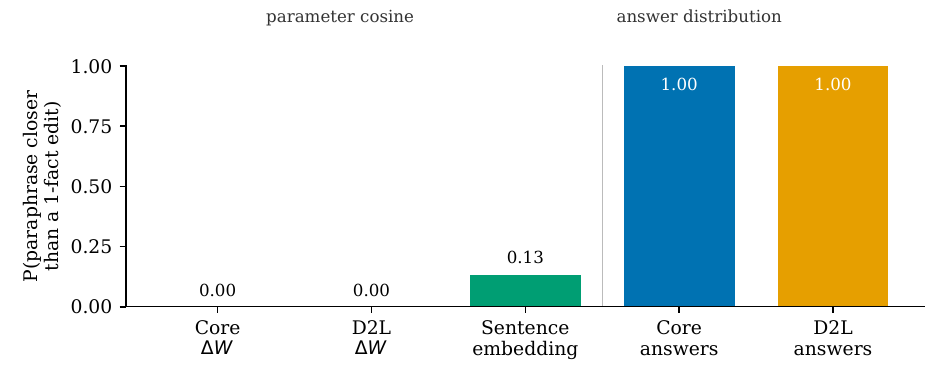}
\caption{Probability that a paraphrase is closer to the anchor than a one-attribute edit, on the same \Nanchors{} anchors.
Left: cosine similarity of the gauge-invariant update, and of a sentence embedding.
Right: Jensen--Shannon divergence of the answer distributions.
Core and D2L agree with each other in each panel and disagree across panels.}
\label{fig:dissociation}
\end{figure*}

Figure~\ref{fig:dissociation} is the result.
In parameter space the paraphrase is closer than a one-attribute edit for none of the anchors: probability \PparamCore{} for Core and \PparamDtwoL{} for D2L.
The sentence embedding, which is free to use token overlap, reaches only \PparamSent{}.
A second parameter statistic makes the wording dominance sharper.
The fact-over-template win rate asks whether the same facts in another template are closer than different facts in the same template.
Chance is one half.
Core's $\Delta W$ wins with probability \WinParamCore{}, D2L with probability \WinParamDtwoL{}, and the sentence embedding with probability \WinParamSent{}.
Facts are not absent from the weights.
Linear probes recover several attributes on held-out entities (Appendix~\ref{app:geom}).
They sit in a subspace that does not drive cosine similarity.

\begin{figure*}[t]
\centering
\includegraphics[width=\textwidth]{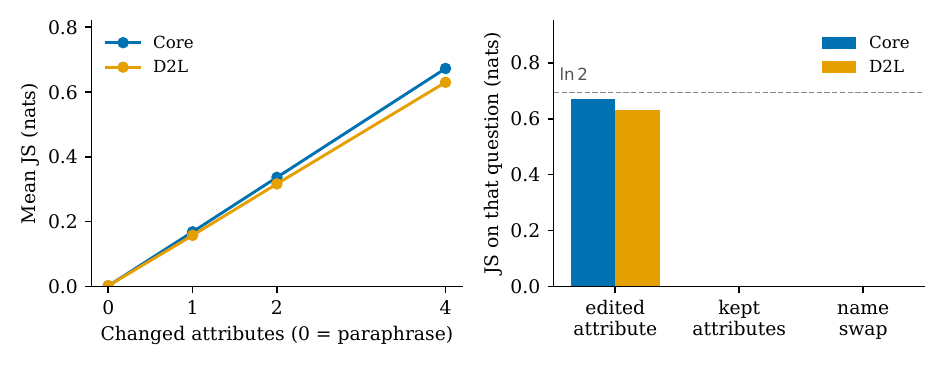}
\caption{Answer divergence from the anchor.
Left: mean Jensen--Shannon divergence against the number of changed attributes. Zero is the paraphrase.
Right: a one-attribute edit, split into the edited question, the three questions whose values were kept, and a name swap that keeps all four attributes.
The dashed line is $\ln 2$, the divergence between two different one-hot distributions.}
\label{fig:js}
\end{figure*}

The answer distributions reverse the order.
The paraphrase is closer than a one-attribute edit with probability \PfuncCore{} $[\PfuncCoreLo, \PfuncCoreHi]$ for Core and \PfuncDtwoL{} for D2L.
The paired difference is $\PfuncDiff$ $[\PfuncDiffLo, \PfuncDiffHi]$.
The two functions match.
Mean divergence from the anchor is \JSparaCore{} after a paraphrase and \JSeOneCore{} / \JSeTwoCore{} / \JSeFourCore{} after one, two, and four edits for Core, and \JSparaDtwoL{}, \JSeOneDtwoL{}, \JSeTwoDtwoL{}, \JSeFourDtwoL{} for D2L (Figure~\ref{fig:js}, left).
Spearman correlation between divergence and the number of changed attributes is \RhoCore{} and \RhoDtwoL{}.

The mass of a one-attribute edit lands on the edited question.
Divergence on that attribute is \JSchCore{} for Core and \JSchDtwoL{} for D2L, against $\ln 2$ for a complete switch, while the three kept attributes stay at \JSkCore{} and \JSkDtwoL{} (Figure~\ref{fig:js}, right).
The argmax answer changes on a fraction \ArgECore{} (Core) and \ArgEDtwoL{} (D2L) of attribute questions, which is one question in four.
Accuracy against the value written in the edited document is \AccChCore{} and \AccChDtwoL{} on the changed attribute, and \AccKpCore{} and \AccKpDtwoL{} on the kept ones.
On the unedited documents, the adapter's argmax matches the written value with probability \InstCore{} (Core) and \InstDtwoL{} (D2L), against \InstNone{} with no adapter.
The hypernetworks install the attributes they are given.

The entity name is not part of the installed function.
A name swap that keeps all four attributes has divergence \JSnCore{} (Core) and \JSnDtwoL{} (D2L), smaller than the paraphrase.
The probability that the paraphrase is closer than the name swap is therefore only \PnameCore{} $[\PnameCoreLo, \PnameCoreHi]$ for Core and \PnameDtwoL{} $[\PnameDtwoLLo, \PnameDtwoLHi]$ for D2L.
Asking the renamed document about the name written in it, rather than about the original name, gives the same divergence.
The adapter answers with the document's attribute values whichever name the question uses.

Linear interpolation of two core vectors switches which document is answered and does not build a midpoint.
Mean probability of the first endpoint's answer moves from \InterpZero{} to \InterpOne{}, and the probability of a numeric midpoint at the halfway mixture is \MidP{} (Appendix~\ref{app:arith}).

\section{What the function does on ordinary questions}
\label{sec:qa}

The probe uses short synthetic text and a closed candidate set.
Reading comprehension is a different test: open generation, longer documents, and word overlap with a reference answer.
We report it as a bound on the installed function, using the same two checkpoints.

On the training distribution, 500 test examples each of SQuAD, DROP, and ROPES \citep{rajpurkar2016squad,dua2019drop,lin2019ropes}, word F1 is \IdIclS{} / \IdIclD{} / \IdIclR{} with the document in the prompt, \IdDtwoLS{} / \IdDtwoLD{} / \IdDtwoLR{} for D2L, \IdCoreS{} / \IdCoreD{} / \IdCoreR{} for Core, and \IdNoneS{} / \IdNoneD{} / \IdNoneR{} with no document (Table~\ref{tab:id}).
Core is \RatioS{}, \RatioD{}, and \RatioR{} times D2L on the three sets.
Both adapters sit well above the no-document baseline and well below in-context reading.
DROP is the one set where Core is slightly ahead of D2L.

\begin{table}[t]
\centering
\small
\begin{tabular}{lrrrr}
\toprule
Dataset & ICL & D2L & Core & None \\
\midrule
SQuAD & \IdIclS & \IdDtwoLS & \IdCoreS & \IdNoneS \\
DROP & \IdIclD & \IdDtwoLD & \IdCoreD & \IdNoneD \\
ROPES & \IdIclR & \IdDtwoLR & \IdCoreR & \IdNoneR \\
\bottomrule
\end{tabular}
\caption{In-distribution word F1, 500 examples.}
\label{tab:id}
\end{table}

\begin{figure*}[t]
\centering
\includegraphics[width=\textwidth]{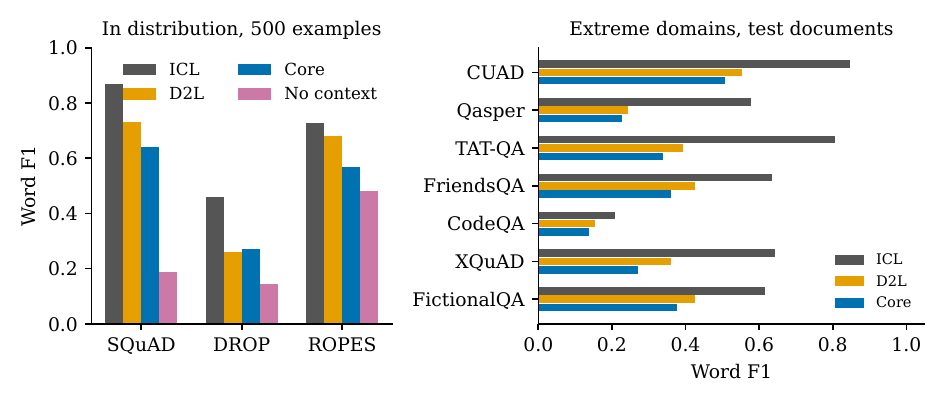}
\caption{Word F1 with the document in the prompt (ICL), with each adapter, and with no document.
The right panel is the extreme-domain test set, excluding the English XQuAD control and the long-answer news set, which is reported as key-token recall in Appendix~\ref{app:ood}.}
\label{fig:qa}
\end{figure*}

Outside that distribution the gap widens, and it widens against Core.
On eight domains chosen to differ in genre, language, or the novelty of the facts, with documents no longer than the training pack, Core's word F1 is \ExtRatio{} $[\ExtRatioLo, \ExtRatioHi]$ times D2L.
The paired difference is $\ExtDiff$ $[\ExtDiffLo, \ExtDiffHi]$.
As a fraction of the gain of in-context reading over the no-document baseline, Core captures \ExtGapCore{} and D2L captures \ExtGapDtwoL{}.
Figure~\ref{fig:qa} shows the per-domain pattern: both adapters move with the document, and Core is lower on every domain in the figure.
A six-dataset MRQA sample \citep{fisch2019mrqa} is milder, with Core at \OodRatio{} times D2L (average F1 \OodCore{} against \OodDtwoL{}; Appendix~\ref{app:ood}).
The compact code does not generalize better than the full adapter.

Two further operations were candidates for making the memory more useful, and neither changes the comparison.
Test-time tuning of $C$ for 50 steps, on self-generated questions about the test document, gains $\TttCoreGain$ $[\TttCoreGainLo, \TttCoreGainHi]$ F1 on three of the extreme domains.
The dev-chosen checkpoint remains $\TttCoreBelow$ below untuned D2L.
Tuning the full D2L factors gains \TttDtwoLGain{} and is still $\TttDtwoLGap$ below in-context reading (Appendix~\ref{app:ood}).
A matched 3{,}000-step fine-tune that trains both models to answer from a sum of adapters does make sums carry information: at eight documents, word F1 is \CompKEightCore{} for Core and \CompKEightDtwoL{} for D2L, against \CompKEightIcl{} in context and \CompKEightNone{} with no document.
Retention relative to a single document in that pool is \CompRetCore{} for Core and \CompRetDtwoL{} for D2L.
The same fine-tune lowers single-document SQuAD from \IdCoreS{} to \FtCoreS{} (Core) and from \IdDtwoLS{} to \FtDtwoLS{} (D2L).
Addition is a trainable operator.
It is not specific to the core, and it does not approach in-context reading.

\section{Related work}

Doc-to-LoRA is the parent method: a perceiver hypernetwork emits a LoRA that stands in for a document \citep{charakorn2026doctolora}.
We use the released checkpoint as one of the two objects under study, and we train the shared-basis core in the same setting so that the comparison is about the code a document is given, not about a different base model.
Doc-to-Atom compiles the same base model into routed micro-adapters \citep{diao2026doc2atom}.
That design asks which piece of a document to install.
Our measurement asks what a single installed adapter contains.

Parametric retrieval trains or generates a LoRA per passage and sums the retrieved ones \citep{su2025prag}.
Soft-token compressors store a document as a handful of vectors in the residual stream rather than as a low-rank update \citep{louis2025pisco}.
We do not run those systems.
The question here is the content of an amortized document LoRA, and the answer does not depend on a serving comparison.

Factual localization and editing rewrite activations or weights of a base model so that a particular subject takes a new attribute \citep{meng2022rome}.
The adapters in this paper are a different object.
They are generated per document, discarded between documents, and applied on top of a frozen model.
The probe is in the same spirit as an attribute intervention: change one field, and see what moves.
What moves is the answer tied to that field.
What does not move is the geometry of the weights, which continues to group documents by how they are phrased.

Weight-space learning treats a population of networks as data.
The geometry in Section~\ref{sec:split} is that program applied to a population of generated adapters.
The useful correction is that cosine similarity on those adapters is a poor readout of the function they implement.
A sentence embedding, which never sees the hypernetwork, is closer to a content geometry than $\Delta W$ is.

\section{Conclusion}

On Gemma-2-2B-IT, an amortized document LoRA installs the attribute values it is shown and does not install the entity name or the template.
The parameters that implement this function are organized by wording, for the official Doc-to-LoRA checkpoint and for a core that stores \StorageRatio{} times fewer numbers.
The function supports question answering, captures roughly half the benefit of reading the document in context on distant domains, and remains there when the adapter is tuned or when several adapters are added.
The compact code is a storage result.
It is not a more faithful document memory.

\section*{Limitations}

The dissociation is measured on one base model and one hypernetwork family.
Core and D2L agreeing is evidence against an artifact of the rank-32 core.
It is not evidence about adapters trained by gradient descent on a single document, about other ranks, or about larger models.
The headline probe uses fictional entities, eight hand-written templates, and a twelve-way candidate set.
Install accuracy near one shows that the adapters use those attributes.
It does not show that the same split holds for a naturally occurring document whose wording and facts cannot be crossed experimentally.
The question-answering results are that second measurement, and they are aggregate word overlap, not an attribute-level trace.

Documents in the extreme evaluation are capped at the training context length, so the study does not test longer inputs.
News-26 has long references and a research-only license; we report it with key-token recall and do not treat its word F1 as comparable.
CodeQA questions are templated from docstrings.
XQuAD is a translation of English paragraphs.
Chinese scores are character F1.
Four MRQA test-time runs in an earlier round were incomplete; the extreme-domain tuning run that we report finished, and the incomplete round is not used.

The paper does not claim that a document LoRA should replace a prompt, nor that \NparamsCore{} numbers are the right capacity for a corpus.
Those are system questions.
The evidence here stops at what the generated adapter stores, and at how far that stored function is from in-context reading.

\section*{Ethical considerations}

The probe entities are synthetic.
No real person's attributes were edited.
The reading-comprehension sets are existing public benchmarks, used as published.
The post-cutoff news sample is a small research pilot with a restrictive license, and it is reported only as a secondary number.
The finding that a document adapter can ignore an entity's name and still emit the associated attributes is a description of this system, and it is a reason to treat such adapters as an untrusted memory rather than as a citation.

\bibliography{references.bib}

\appendix

\section{Parameter geometry}
\label{app:geom}

The parameter numbers in Section~\ref{sec:split} use the $\Delta W$ cosine on the facts set.
The same geometry was computed for several other representations of each adapter, including the raw core, a layer-balanced kernel, the hypernetwork's latent, and a gauge-dependent flattening of D2L's factors.
Every adapter representation has a fact-over-template win rate near the $\Delta W$ values \WinParamCore{} and \WinParamDtwoL{}, far below the sentence embedding's \WinParamSent{}.
Removing the top principal components, or centering within a template, raises the win rate, which is the signature of a few wording directions dominating cosine while the entity signal is spread over many smaller ones.

Linear probes on held-out entities recover attribute identity from $\Delta W$ well above the sentence embedding for several fields, including profession and instrument, and they also recover the template identity at accuracy one.
Decodable content and cosine geometry are different claims.
Only the second is what a nearest-neighbor lookup on adapters would use.

Half-document retrieval, where one half of a passage is the query and the other half is the target, favors D2L over Core by a small recall-at-one margin whose interval excludes zero.
Topic and sentiment probes on news and review sets do not separate the two adapters by a meaningful amount.
No geometry task in that suite shows Core to be the more content-addressed parameter space.

\section{Reading comprehension beyond the probe}
\label{app:ood}

\begin{table}[t]
\centering
\footnotesize
\setlength{\tabcolsep}{3.5pt}
\begin{tabular}{lrrrrr}
\toprule
Dataset & ICL & No ctx & D2L & Core & Core/D2L \\
\midrule
BioASQ & 0.808 & 0.477 & 0.653 & 0.626 & 0.958 \\
DuoRC & 0.661 & 0.054 & 0.323 & 0.255 & 0.789 \\
RACE & 0.617 & 0.067 & 0.422 & 0.366 & 0.868 \\
RelationExt & 0.855 & 0.246 & 0.850 & 0.823 & 0.968 \\
TextbookQA & 0.761 & 0.477 & 0.579 & 0.565 & 0.977 \\
NewsQA & 0.628 & 0.070 & 0.396 & 0.378 & 0.956 \\
SQuAD & 0.880 & 0.197 & 0.740 & 0.698 & 0.942 \\
OOD average & 0.722 & 0.232 & 0.537 & 0.502 & 0.935 \\
\bottomrule
\end{tabular}
\caption{MRQA-style word F1, 500 questions per dataset. The OOD average is the unweighted mean of the six sets above SQuAD. SQuAD here is a fresh 500-question sample, distinct from Table~\ref{tab:id}.}
\label{tab:ood}
\end{table}

\begin{table}[t]
\centering
\footnotesize
\setlength{\tabcolsep}{3.5pt}
\begin{tabular}{lrrrrr}
\toprule
Domain & Q & ICL & No ctx & D2L & Core \\
\midrule
CUAD & 817 & 0.847 & 0.002 & 0.553 & 0.506 \\
Qasper & 456 & 0.579 & 0.073 & 0.245 & 0.227 \\
TAT-QA & 559 & 0.806 & 0.043 & 0.394 & 0.339 \\
FriendsQA & 750 & 0.634 & 0.054 & 0.426 & 0.361 \\
CodeQA & 353 & 0.208 & 0.040 & 0.154 & 0.137 \\
XQuAD & 562 & 0.644 & 0.074 & 0.361 & 0.272 \\
FictionalQA & 750 & 0.617 & 0.059 & 0.427 & 0.376 \\
News-26 & 323 & 0.292 & 0.042 & 0.208 & 0.171 \\
\bottomrule
\end{tabular}
\caption{Word F1 on extreme-domain test documents. News-26 references are long, so its F1 is depressed for every method. Key-token recall on News-26 is 0.239 (ICL), 0.136 (D2L), and 0.102 (core).}
\label{tab:extreme}
\end{table}

\begin{table}[t]
\centering
\footnotesize
\setlength{\tabcolsep}{3.5pt}
\begin{tabular}{lrrr}
\toprule
Language & ICL & D2L & Core \\
\midrule
Arabic & -0.324 & -0.512 & -0.436 \\
German & -0.182 & -0.294 & -0.288 \\
Russian & -0.255 & -0.343 & -0.350 \\
Chinese & -0.017 & -0.172 & -0.158 \\
\bottomrule
\end{tabular}
\caption{XQuAD F1 drop relative to the same questions in English (translated minus English). Chinese is character-level F1.}
\label{tab:xquad}
\end{table}

On the extreme set, a further 3{,}000-step fine-tune aimed at composition changes single-document F1 by $\CftCore$ (Core) and $\CftDtwoL$ (D2L) relative to the 80{,}000-step checkpoints.
The Core--D2L gap is unchanged.

\begin{table}[t]
\centering
\footnotesize
\setlength{\tabcolsep}{3.5pt}
\begin{tabular}{lrl}
\toprule
Comparison & Diff. & 95\% CI \\
\midrule
Core, $C$ only, $K{=}50$ vs $0$ & 0.039 & [0.006, 0.071] \\
Core, dev-chosen $K$ vs $0$ & 0.027 & [-0.007, 0.060] \\
D2L LoRA, dev-chosen $K$ vs $0$ & 0.044 & [0.012, 0.079] \\
Chosen core vs untuned D2L & -0.058 & [-0.099, -0.017] \\
Chosen D2L vs ICL & -0.199 & [-0.247, -0.153] \\
Chosen D2L vs untuned D2L & 0.044 & [0.013, 0.079] \\
\bottomrule
\end{tabular}
\caption{Test-time tuning on TAT-QA, FriendsQA, and FictionalQA. Intervals are paired document bootstraps stratified by domain. $K$ is the number of adaptation steps.}
\label{tab:ttt}
\end{table}

Dev-chosen learning rates for several variants sit on the low edge of the grid that was searched, so a lower grid could move the curves.
It would have to move them a long way to reach in-context reading: the dev-chosen D2L adapter is still $\TttDtwoLGap$ below that baseline.
FriendsQA and FictionalQA include documents whose self-generated question sets are shorter than the twelve queries the trainer expects, and those documents train on the shorter set.

\section{Addition and interpolation}
\label{app:arith}

The composition pool is a SQuAD-style set built so that each question has one designated document among $k$ distractors.
Both hypernetworks are fine-tuned for 3{,}000 steps to answer from the sum of the $k$ adapters, with $k$ up to 8 during training.
At $k = 8$ on the held-out pool, summed Core adapters score \CompKEightCore{} and summed D2L adapters score \CompKEightDtwoL{}, against \CompKEightIcl{} with the eight documents in the prompt and \CompKEightNone{} with none.
D2L retains more of its single-document score (\CompRetDtwoL{} against \CompRetCore{}).
Core's remaining advantage on this task is the parameter count, which stays \NparamsCore{} no matter how many documents are summed, while a concatenated D2L adapter grows with $k$.

Interpolation uses the training-format core checkpoint on 36 synthetic pairs.
The mixture $(1-\lambda) C_A + \lambda C_B$ moves the mean probability of A's answer from \InterpZero{} at $\lambda = 0$ through \InterpMid{} at $\lambda = 0.5$ to \InterpOne{} at $\lambda = 1$.
The path is ordered.
At the halfway point the model is usually still on one endpoint.
On numeric pairs, the probability of the arithmetic midpoint at $\lambda = 0.5$ is \MidP{}, and that midpoint is not the argmax.
Steering along a contrast estimated on held-out pairs moves a magic-number axis and does not move city, year, or profession.
These are properties of $C$ as a vector.
They are separate from the answer-distribution result, which does track attributes when the document itself is edited and re-encoded.

\section{Reproducing the numbers}
\label{app:repro}

Every digit in the tables and every bar in the figures is written by \texttt{paper/figures/make\_figures.py} from the result files of the experiments.
The script does not load a model.
Re-running it refreshes \texttt{paper/shared/numbers.tex}, the tables in the appendix, and the three figures.
The commands that produce the result files, the checkpoint paths, and the split between CPU aggregation and GPU evaluation are in the repository note \texttt{paper/REPRODUCIBILITY.md}.
Intervals are paired bootstraps, over anchors for the probe and over documents for the reading-comprehension comparisons, with questions from the same document kept together.

\end{document}